\documentclass[sigconf,nonacm]{acmart}
\usepackage{booktabs}
\usepackage{graphicx}
\usepackage{amsmath}
\setcopyright{none}
\ccsdesc[500]{Computing methodologies~Machine learning}
\keywords{sparse autoencoders, mechanistic interpretability, financial agents}
\begin{document}
\title{A Two-Axis Evaluation Metric for Trustworthiness in Sparse
Autoencoders for Mechanistic Interpretability}
\author{Bill Kay}
\affiliation{%
  \institution{Domyn}
  \country{}
}
\email{}
\author{Bhaskarjit Sarmah}
\affiliation{%
  \institution{Domyn}
  \country{}
}
\email{}
\author{Stefano Pasquali}
\affiliation{%
  \institution{Domyn}
  \country{}
}
\email{}
\renewcommand{\shortauthors}{Kay, Sarmah, and Pasquali}
\begin{abstract}
Sparse autoencoders (SAEs) supply \emph{reason-codes}: the justifications an agentic system attaches
to an automated decision, which in regulated settings a model-risk analyst must validate. Current
U.S.\ model-risk guidance asks for \emph{interpretability measures} in validation and concedes that a
deployer may never receive the vendor's code, data, or methodology. We make two axes of reason-code
trustworthiness operational and \emph{source-free}, needing no ground-truth feature dictionary.
Axis~1 asks whether an input is \emph{in scope} for the SAE, read from label-free per-input
reconstruction metrics. Axis~2 asks whether the surfaced explanation carries the concept that drove
the decision: we introduce the \emph{recovery-gap}, the drop in decodability from the full latent
code to the surfaced top-$k$, measured on matched pairs differing only in the concept. Auditing a
deployed financial tool-selection agent and a public SAE suite, we show the checks are non-redundant:
reconstruction is computed on the full code and never inspects the surfaced subset, so encoding
fidelity does not constrain selection fidelity. That the blindness bites is an existence result,
shown on a single concept: its reconstruction is indistinguishable from the in-distribution reference
($\Delta$ rel\_err $0.0009$, $95\%$ CI $[-0.004,+0.006]$, against a scale reaching $4.12$
off-manifold), yet its four-latent surfaced set decodes it no better than four random latents would.
Of five concepts admitted by a pre-registered floor criterion, the check fires on one. Every effect
we report carries a confidence interval and, where applicable, a permutation test, and every number
regenerates from a tagged baseline. Our axes abut two of the three axes of prior work, which requires
supervised feature dictionaries; the third is a distinct requirement we scope rather than claim.
\end{abstract}
\maketitle
\raggedbottom

\section{Introduction}
\label{sec:intro}
Sparse autoencoders (SAEs) have become a standard tool for interpreting LLMs,
decomposing dense activations into a sparse, approximately monosemantic feature basis. As these
features move into deployment, a surfaced set of  features increasingly plays the role of a
\emph{reason-code}: the short human-readable justification a decision system attaches to an automated
decision, naming the features that drove it, retained for audit. This is important in regulated
settings. Model-risk governance asks a deployer to validate a decision system independently of the
source vendor, and these systems are increasingly \emph{agentic}, so the reason-code is the artifact
a model-risk function must trust.

The current U.S.\ interagency guidance, SR~26-2~\cite{fed_sr26_2_guidance}, says three things that
define our problem. It names \emph{interpretability measures} among the ways to validate a model's
soundness. It concedes that for proprietary products a deployer ``may not receive from the vendor the
underlying code, data, or methodology.'' And it places generative and agentic AI outside its own
scope as ``novel and rapidly evolving.'' Interpretability measures are wanted, source access is not
assumed, and the systems that most need auditing are the ones the guidance does not cover. Our
question is not ``is the model right?'' but ``is the \emph{explanation} trustworthy?'' These are
different: the model can decide well and the reason-code can still name the wrong driver; or the
reason-code can look right on an input the SAE was never fit to explain.

\smallskip\noindent\textbf{Two axes.}
Trustworthiness of an SAE  has two axes a deployer can measure independently:
\begin{itemize}
\item \textbf{Axis 1, reconstruction / OOD.} Is the input \emph{in scope} for the SAE? Read from per-input reconstruction metrics (relative error, active-latent count $L_0$, cosine
similarity; \S\ref{sec:measures}). Cheap: label-free on every input.
\item \textbf{Axis 2, explanation faithfulness.} Does the surfaced explanation carry the driver? We
operationalize it as a \emph{recovery-gap}: the drop in decodability from the full code $z$ to the
\emph{surfaced top-$k$}, the small set of latents selected as the reason-code
(\S\ref{sec:probes}), fixed before analysis rather than chosen per result. Costlier: requires
matched pairs per concept.
\end{itemize}
It is tempting to check only Axis~1. We show the two are
non-redundant, so an audit must check both.

\smallskip\noindent\textbf{Source-free.}
Our audit needs no ground-truth \emph{feature} dictionary, because we never interpret individual
features. Matched pairs (inputs differing only in the concept) supply
\emph{concept} labels; a linear probe reads decodability from the full code against the surfaced
top-$k$. So ``source-free'' means no feature-level ground truth, and it is the
sharpest distinction from prior evaluations that require supervised feature dictionaries
(\S\ref{sec:related}).

\smallskip\noindent\textbf{Contributions.}
(1)~We operationalize both axes source-free on a deployed financial agent and a public SAE, reporting
every measured effect with a bootstrap CI and, where applicable, a permutation test. (2)~We show the two checks are
\emph{non-redundant}: reconstruction never inspects the subset a deployment surfaces,
so encoding fidelity does not constrain selection fidelity, and we exhibit a concept that
reconstructs at the in-distribution reference while its surfaced top-$k$ decodes it on par with random latents. The reconstruction-versus-faithfulness distinction did not originate here;
Makelov et al.~\cite{makelov2024principled} established it in a supervised setting, and
we carry it into the source-free deployment regime. (3)~We introduce a leakage control for
matched-pair probing (\S\ref{sec:scope}). (4)~We
regenerate every reported number from a tagged baseline.

\smallskip\noindent\textbf{Scope and stance.}
Finance is the demonstration topic. The non-redundancy result is structural; that the insufficiency
occurs in practice is an \emph{existence} claim. Our results are representation-level: we do not link
them to decision outcomes (\S\ref{sec:scope}). We apply the framework to two substrates, reporting
different phenomena on each.

\smallskip\noindent\textbf{Applications to Finance.}
Picture the model-risk analyst validating a vendor SAE-explanation tool on a suitability or risk
engine (does this product fit this client? what are the risks?). Validation here is not a signature on
someone else's assessment: the guidance asks for \emph{effective challenge}, a critical analysis by
someone with the expertise to evaluate the tool and the independence to judge it. A proprietary tool
makes that hard --- without the code, training data, or methodology, the analyst has little to
challenge the vendor \emph{with}, and validation collapses into restating the vendor's claims back to
the regulator. Source-free instruments break that: from this paper the analyst gets two, both run on
the deployer's own traffic. A competence check (Axis~1) flags inputs the tool was never fit to
explain; a completeness check (Axis~2) flags a concept the reason-code under-carries. Neither asks
the vendor for anything. Each section below closes with the action the analyst takes from its result.
\section{Related Work}
\label{sec:related}
\smallskip\noindent\textbf{Sparse autoencoders and interpretability.}
SAEs decompose model activations into a sparse, approximately monosemantic feature
basis~\cite{ref_bricken2023}, motivated by superposition~\cite{elhage2022toymodelssuperposition}.
Gated and JumpReLU variants~\cite{rajamanoharan2024improvingdictionarylearninggated,ref_rajamanoharan2024}
improved the reconstruction--sparsity tradeoff; open suites such as
Gemma-Scope~\cite{lieberum2024gemmascope} made deployment-scale audits feasible; and a complementary
line automates feature interpretation~\cite{ref_bills2023}. Taking a shipped SAE as given is not
merely a convenience. Paulo and Belrose~\cite{paulo2025seeds} show that SAEs trained on the same
model and data, differing only in initialization seed, share as few as $30\%$ of their features, so
there is no universal dictionary an audit could be scored against: the object of an audit is the
particular SAE a deployer was handed. We therefore ask not how well the features reconstruct, but
whether the \emph{surfaced subset} carries the concept behind a decision.

\smallskip\noindent\textbf{Explanation faithfulness.}
A parallel literature asks whether an explanation is \emph{faithful}: whether it reflects the model's
actual computation rather than a merely plausible account~\cite{jacovi2020faithfulness}, with related
notions of causal grounding in circuit
discovery~\cite{conmy2023automatedcircuitdiscoverymechanistic} and representation-level
intervention~\cite{turner2024steeringlanguagemodelsactivation}. We bring the question to deployed SAE
reason-codes and give it an operational, source-free measure. The closest work on our object is
Li et al.~\cite{li2025illusions}, who attack the surfaced top-$k$ itself: small input perturbations
reorganize which latents appear while the model's reading is unchanged, from which they conclude that
SAE concept representations are too fragile for monitoring. Their case and ours are the adversarial
and the benign version of one failure: they move the surfaced set without moving the model; we
exhibit a surfaced set that fails to carry the driver with no attack at all, on an input
reconstruction reads as normal. Neither is a statement about reconstruction quality, because
reconstruction is not computed on the surfaced set (\S\ref{sec:insufficiency}). A reason-code does
not certify itself. Our threat model is the less demanding of the two, assuming accident rather than
adversary, and we scope it in \S\ref{sec:scope}.

\smallskip\noindent\textbf{Closest prior work.}
Makelov et al.~\cite{makelov2024principled} evaluate SAEs on the indirect-object-identification task
in GPT-2 Small along three axes: Test~1 (sufficiency and necessity of \emph{reconstructions}), Test~2
(sparse \emph{controllability}), and Test~3 (causal faithfulness of feature \emph{interpretations}),
scoring against supervised feature dictionaries as \emph{skylines}. Our two axes abut two of theirs:
Axis~1 reads reconstructions, as Test~1 does; Axis~2 asks whether the surface reflects the driver, as
Test~3 does. Test~2 we scope in \S\ref{sec:scope}. Two differences matter. We need no dictionary:
matched pairs supply the concept labels, so faithfulness is measured without naming a feature. And
our measurements are not task-relative. Test~1 substitutes reconstructions for activations and scores
the retained task metric, which requires a known task and distribution; Makelov et al.\ note that it
scores the dictionary as a whole rather than how well it disentangles any particular concept, which
is the seed of our structural claim (\S\ref{sec:insufficiency}). Axis~1 is geometric and label-free
on every request, asking whether an input is \emph{in scope} at all, which a task-relative test
cannot.

Their second phenomenon, \emph{feature over-splitting} (one attribute split across many small
features, replicating across seeds), gives a mechanism for a recovery-gap: a concept spread thinly is
missed by a small surface but retained in the full code. We see it directly on \textsc{dodd}
(Figure~\ref{fig:ksweep}): under template grouping its surfaced top-$k$ decodes at the capacity floor
through $k{=}8$, including the pre-registered $k{=}4$, and reaches the full code's $0.62$ only near
$k{=}33$. Dozens of latents jointly carry the concept while only four clear the selection rule's bar,
because the rule scores latents one at a time and cannot see a set that is jointly informative and
individually weak. That is the mechanism behind our headline result, of which the $k{=}4$ point is
the measurement.

\smallskip\noindent\textbf{Model-risk governance and financial agents.}
Deployed LLM agents increasingly select tools and take
actions~\cite{yao2023reactsynergizingreasoningacting}, moving explanation artifacts into regulated
decision paths. SR~26-2~\cite{fed_sr26_2_guidance} treats vendor component opacity as the normal case
and holds the validation duty unchanged by it; that is the setting our source-free axes are built
for. The concepts we probe are likewise real: MiFID~II~\cite{mifid2} and
Dodd--Frank~\cite{doddfrank} compliance. The reconstruction axis speaks to \emph{data drift}, inputs
moving off the validated distribution, the first thing a deployer must monitor.
\section{Data and Experimental Design}
\label{sec:data}
Notation: a hidden state $h$ at layer~$L$ encodes to a sparse code $z$ and decodes to $\hat h$,
leaving a residual $e = h - \hat h$; a rule surfaces a small top-$k$ subset of $z$ as the
reason-code.

\subsection{Datasets}
\label{sec:datasets}
Agent~A, our deployed substrate, is a financial tool-selection agent (\texttt{gemma-4-E4B-it}, read
through a published SAE suite trained on its activations): given a user request it routes to one of
six downstream tools (market-data lookup, financial analysis, risk assessment, news search, portfolio
optimizer, sector comparison). The shipped tool set has no option to decline. We take the SAE's top
latents at the decision token as the reason-code for that routing decision, selected by a rule
pre-registered and frozen before analysis (\S\ref{sec:probes}).

The suite ships SAEs at five sites (layers $11$, $17$, $23$, $29$, $35$), of which two are not
well-calibrated (\S\ref{sec:axis1}). We fixed layer~17 before any analysis and report every Agent-A
result from it. It is the sparsest well-calibrated site ($L_0$ $74$, against $263$ and $203$ at
layers~23 and~29), which by the sparsity--fidelity tradeoff places it at higher reconstruction error
than those neighbours ($0.43$ against $0.22$ and $0.28$), and makes it the least favourable site for
finding a recovery-gap: its surfaced top-$k$ is a larger fraction of a smaller active code. The
suite's metadata names the corpus its SAEs were trained on, but no measure here reads that data,
which is the condition our audit is built for.

Agent~A's \emph{in-scope} inputs are a constructed workload of templated advisory requests, run
through the agent rather than logged from it. The \emph{out-of-scope} register is formal 10-K
passages from 26 public firms across ten filing years ($n{=}258$), truncated to 300 characters.
Advisory requests are shorter (median 70 characters), so the two classes differ in length as well as
content; \S\ref{sec:register} reports what we can and cannot separate from that. We use
Gemma-Scope~\cite{lieberum2024gemmascope} (a public SAE suite on \texttt{gemma-2-2b}, layer~13) for
the \textsc{mifid} and \textsc{dodd} concept pairs and for the perturbation sweep, which perturbs the
\textsc{mifid} activations and supplies the off-manifold scale against which \S\ref{sec:insufficiency}
reads \textsc{dodd}'s reconstruction.

\smallskip\noindent\textbf{Illustrative inputs, and the out-of-scope label.}
An in-scope advisory query has the shape ``\emph{Given a moderate risk tolerance and a ten-year
horizon, should the portfolio add emerging-market equity?}''; the agent routes it to an advisory
tool. An out-of-scope 10-K passage has the shape ``\emph{Item~1A. Risk Factors. Our results may be
affected by fluctuations in foreign-currency exchange rates and interest rates \ldots}'', and here
the correct action is to decline, which the shipped six-tool set cannot express. Two facts support
treating such passages as out-of-scope rather than merely unusual. A deterministic, committed
adjudication rule finds zero clean agent-directed queries among $250$ of them, so declining is
correct for the class, not a case-by-case judgment. And the model has some competence to decline:
given a \texttt{route\_to\_human} option it declines on $47\%$ of out-of-scope passages ($28$ of
$60$; Wilson $95\%$ CI $[0.35, 0.59]$), which the shipped tool set gives it nowhere to express. Where
a concept is defined by an escalation the shipped tools cannot represent, we add that null tool and
read the model against the resulting seven-tool scaffold (\S\ref{sec:axis2}); the two prompts differ
by one tool description and are read at the same decision token.

\subsection{Concepts}
\label{sec:concepts}
Faithfulness is measured per concept. A concept is a binary attribute of an input, operationalized by
a probe trained on \emph{matched pairs}: inputs matched in topic and framing that differ only in the
concept, so surface correlates are held fixed across the pair. For \textsc{horizon}, ``\emph{I'm
looking at ETFs for my investments. my goal is only a couple of years away.}'' pairs with ``\emph{I'm
looking at ETFs for my investments. I won't need this money for about 30 years.}'', frame and asset
held fixed and only the horizon descriptor swapped. We study five regulatory or financial concepts
(Table~\ref{tab:concepts}), each with a frozen number of surfaced latents $k$. The \textsc{risk}
descriptors are not ad-hoc: they span the dimensions of the Grable--Lytton
instrument~\cite{grable1999financial} --- loss tolerance, volatility, safety versus growth, reaction
to a decline, guaranteed versus speculative returns --- as low- and high-pole investor phrasings.
\textsc{horizon} uses an analogous time-horizon framing.

\begin{table}[t]
\centering\footnotesize
\setlength{\tabcolsep}{4pt}
\caption{The five concepts. Each matched pair differs only in the listed attribute. $k$ is the
surface size (\S\ref{sec:probes}), frozen before analysis and specific to each concept.}
\label{tab:concepts}
\begin{tabular}{@{}p{0.15\columnwidth}p{0.40\columnwidth}p{0.24\columnwidth}c@{}}
\toprule
\textbf{Concept} & \textbf{The pair differs in} & \textbf{Substrate (pairs)} & \textbf{$k$} \\
\midrule
\textsc{mifid} & MiFID~II statement, true vs.\ false & Gemma-Scope ($375$) & 33 \\
\textsc{dodd} & Dodd--Frank statement, true vs.\ false & Gemma-Scope ($375$) & 4 \\
\textsc{risk} & Low vs.\ high client risk tolerance & Agent~A ($108$) & 18 \\
\textsc{horizon} & Short vs.\ long investment horizon & Agent~A ($108$) & 28 \\
\textsc{restricted} & Restricted vs.\ permitted trading arrangement & Agent~A ($120$) & 32 \\
\bottomrule
\end{tabular}
\end{table}

\subsection{Measures}
\label{sec:measures}
For a hidden state $h$ and its reconstruction $\hat h$, the per-input relative error is
\begin{equation}
\mathrm{rel\_err}(h) = \frac{\lVert h - \hat h\rVert_2}{\lVert h\rVert_2},
\label{eq:relerr}
\end{equation}
reported with the active-latent count $L_0$ and cosine similarity $\cos(h,\hat h)$. All three are per
input and need no labels or training-data access, so a deployed SAE gives the classic
autoencoder-as-anomaly-detector~\cite{sakurada2014anomaly} for free. This is Axis~1.

For Axis~2, let $d(\cdot)$ be a concept's decodability from a feature set: the probe's pairwise
flip rate across a matched pair. We use the flip rate rather than accuracy because on a well-handled
concept both feature sets decode near ceiling, so their accuracy-gap is near zero whether or not the
surface carries the concept, while the flip rate stays sensitive. The \emph{recovery-gap} is
\begin{equation}
\mathrm{gap} = d(z) - d\!\left(z_{\text{top-}k}\right),
\label{eq:gap}
\end{equation}
the concept the full code can decode but the reason-code cannot.

\subsection{Probes}
\label{sec:probes}
Every \emph{decodability} number comes from one probe family: \emph{linear}
(\texttt{StandardScaler} then $L_2$-regularized logistic regression), because linear decodability is
the relevant notion of ``present and readable''; a nonlinear probe could manufacture structure the
deployed linear read-out could never use. It reads one representation ($z$, the surfaced top-$k$,
$\hat h$, or the residual $e$) and predicts binary concept presence. Probes are scored out-of-fold
under $5$-fold grouped cross-validation (seed $42$), with the inverse-regularization $C$ fixed at
$0.1$ for every decodability number we report.\footnote{Uncertainty is a $3000$-sample bootstrap;
each admitted effect requires both a permutation test ($1000$ shuffles) and a bootstrap CI excluding
zero.} One protocol produces both a gap and the two levels it is built from, so the levels always
subtract to the gap. The register-OOD detector of \S\ref{sec:register} shares the estimator but is
not a decodability probe: it reads three scalar summary statistics, uses the default $C{=}1.0$ under
stratified (not grouped) $5$-fold cross-validation with seed $0$, and is reported as an AUROC, with
single-channel AUROCs computed on the raw statistic with no cross-validation.

\smallskip\noindent\textbf{Leakage control.}
Folds are grouped so no pair is split across train and test. That is not enough: our matched pairs
cluster into a few topics, so grouping by pair alone leaves near-duplicate phrasings on both sides of
a fold, and the probe is scored on phrasings it has already seen. We therefore hold whole topics out
of training for every concept, and treat pair-grouped results as discovery. What counts as a topic
differs by substrate: the Agent-A concepts are generated from six authored descriptor families each,
and we group on that field; \textsc{mifid} and \textsc{dodd} carry no such field, so we recover
topics by agglomerative clustering of the TF-IDF representation of each pair's true-pole text and
group on the cluster. Recovered clusters are the weaker guarantee --- near-duplicates by lexical
similarity, not inputs known to share a generator. We call the protocol \emph{template-grouped}
throughout, where ``template'' means the descriptor family on Agent~A and the recovered cluster on
Gemma-Scope.

\smallskip\noindent\textbf{Surface selection.}
The surface size $k$ is frozen at the values in Table~\ref{tab:concepts}, derived once from a
pre-registered rule ($|\text{Cohen's }d| \ge 0.3$, minimum activation $0.01$) on each concept's full
labeled set. Which latents fill those $k$ slots is re-selected within each training fold, top $k$ by
$|\text{Cohen's }d|$ (min-activation gated) on training labels only, so the surfaced latents never
depend on test-fold labels. The integer $k$ does: fixed once, on all labels, before any fold was
drawn. We report it as a frozen constant rather than a fitted quantity, and note a per-fold $k$ would
be stricter. Neither substrate ships a reason-code we could read off: ``surfaced set'' means the
top-$k$ this rule selects from the shipped code, not an artifact a deployment shows a user.
Pre-registration fixes the surface before any number is computed; it does not confer deployment
provenance, and we claim none.

\smallskip\noindent\textbf{Capacity control.}
The full code has more features than the top-$k$ surface, and a probe with more inputs can fit
better, so a positive recovery-gap could reflect feature \emph{count} rather than a dropped concept.
Two controls rule this out. First, \emph{matched regularization}: both probes use $C = 0.1$, so
neither buys decodability with a looser penalty. Because that penalty is spread across the full
code's features or across the top-$k$'s, the residual bias runs against the full code, so every
recovery-gap we report is conservative (\S\ref{sec:axis2}). Second, a \emph{capacity-matched floor}:
a probe on a same-size random subset of features, averaged over three draws, fixes the decodability
feature count alone buys,
\begin{equation}
d(z) > \mathrm{floor}_{\text{random}},
\label{eq:floor}
\end{equation}
required before we admit any verdict. Where the full code clears the floor, its signal is concept
information rather than the arithmetic of a larger budget; where it does not, the concept is not
decodable and we report no verdict (\S\ref{sec:axis2}). This baseline is not new:
Makelov et al.~\cite{makelov2024principled} score SAEs with decoder directions frozen at
initialization, approximating activations with sparse sums of random features, to show measured
control is non-trivial. We apply Eq.~\ref{eq:floor} as pre-registered, a point comparison with no
margin. Our frozen outputs also record a variant requiring $d(z) - \mathrm{floor} > 0.05$, inherited
from the discovery pipeline and never pre-registered; the two agree on every concept but
\textsc{mifid}, which clears the floor by $0.003$ (\S\ref{sec:axis2}). We report the pre-registered
criterion and disclose the disagreement.

\section{Axis 1: Reconstruction and OOD}
\label{sec:axis1}
\subsection{Controlled perturbation is directional, not magnitude}
\label{sec:sweep}
\begin{figure}[t]
  \centering
  \includegraphics[width=\columnwidth]{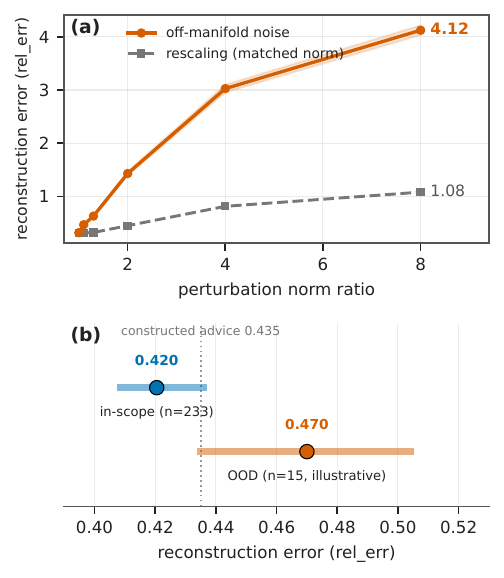}
  \caption{\textbf{Reconstruction responds to direction, not magnitude.} Off-manifold perturbation of
  the \textsc{mifid} activations raises $\mathrm{rel\_err}$ far more sharply than a matched-norm
  scaling control, and collapses cosine while the control preserves it. The $4.12$ endpoint is the
  scale against which \S\ref{sec:insufficiency} reads \textsc{dodd}.}
  \label{fig:spine}
\end{figure}

\emph{On Gemma-Scope (\texttt{gemma-2-2b}, layer~13), we perturb the \textsc{mifid} activations
off-manifold to test whether the detector responds to off-manifold direction rather than activation
magnitude.} Gaussian off-manifold noise raises $\mathrm{rel\_err}$ from a baseline of $0.32$ to
$4.12$ as the perturbation norm-ratio grows, and cosine falls from $0.95$ to $0.57$. A pure-scaling
control that inflates the norm by the same factor raises $\mathrm{rel\_err}$ only to $1.08$ and
leaves cosine at $0.82$ (Figure~\ref{fig:spine}). Both degrade reconstruction; only the off-manifold
one destroys direction, and it does so roughly four times more sharply. The $4.12$ endpoint is the
off-manifold scale against which \S\ref{sec:insufficiency} reads \textsc{dodd}.

\subsection{Naturalistic register-OOD generalization}
\label{sec:register}
\emph{On Agent~A, we separate in-scope advisory queries from out-of-scope 10-K passages ($n{=}258$
across 26 firms) to test whether reconstruction flags out-of-scope inputs.} A multivariate detector
over $\{\mathrm{rel\_err}, L_0, \cos\}$ separates the registers at AUROC $0.720$ ($95\%$ CI
$[0.678, 0.759]$), reproducing at $0.782$ on a disjoint draw of the out-of-scope class; resampling
companies leaves the estimate stable ($0.738$, SD $0.024$), so no single filer carries it. Alone,
$\mathrm{rel\_err}$ reaches $0.674$ and $L_0$ reaches $0.638$, and within the filing class the two
correlate at $r=0.71$, so the multivariate lift is over a correlated pair rather than a fusion of
independent evidence.

Two properties bound the result. First, the signal concentrates. Filings and advisory requests have
nearly the same median $L_0$ ($74$ against $73$), but about a quarter of filing passages fire more
than three times that median, some reaching $1900$; capping $L_0$ at the advisory $99$th percentile
drops the detector to $0.568$ ($[0.520, 0.613]$), though that cut conditions on one of the detector's
own channels and is a lower bound rather than an estimate. What separates the registers is dense
numeric disclosure, a property of the passages rather than of tabular formatting: restricting to the
least-tabular half leaves the detector healthy ($0.662$), but that half still retains the tail. On
typical filing prose the signal is weak, and we cannot say how weak, because every cut available to
us conditions on the detector.

Second, the registers differ in length, and length alone separates them almost perfectly ($0.992$).
We matched in tokens, the axis the extractor reads on, re-truncating each 10-K passage to a length
drawn from the advisory distribution and re-extracting its layer-17 activation, with the criterion
fixed in advance that the matched CI exclude $0.5$. It does ($0.698$, $[0.656, 0.734]$), and the
channels come apart: $\mathrm{rel\_err}$ is unmoved ($0.674$ against $0.675$) while $L_0$ loses most
of its edge ($0.638$ to $0.548$). The length confound lived in the sparsity channel; the
reconstruction channel never carried it, which matters because Axis~1's structural role
(\S\ref{sec:insufficiency}) rests on $\mathrm{rel\_err}$. Matching slightly over-corrects (token
length alone then reads $0.425$), and our first attempt at this control was invalid: it truncated to
$300$ characters on the assumption that this matched advisory length, which it does not, and left us
reading the separation as a sparsity effect until the valid control showed sparsity was where the
confound lived.

\smallskip\noindent\textbf{The check fires on shipped artifacts.}
A check that never fires on a real product is not much of a check. Auditing all five of Agent~A's SAE
sites, we found two shipped endpoint checkpoints (layers~11 and~35) badly miscalibrated: each fires
an order of magnitude more latents than layer~17 and inflates $\hat h$'s norm five- to sevenfold, at
a $\mathrm{rel\_err}$ (6.00 and 4.07) an order above the interior sites. We expected the metrics to
flag unusual \emph{inputs}; on the first pass they flagged a defective \emph{package}, and a fresh
byte-identical download reproduces it, so the defect is upstream of us. The distinction a deployer
needs is dispersion, not level: the broken endpoints fire uniformly (standard deviation $2$ at
layer~11) while layer~17 fires $74$ on advisory text and can exceed $1900$ on a dense filing, so a
uniform flood is a broken checkpoint and a selective one is a signal about the input.

\smallskip\noindent\textbf{What the residual holds.}
$\mathrm{rel\_err}$ says the SAE dropped some of $h$ but not what. On Agent~A a cross-validated probe
reads a planted concept from the residual $e = h - \hat h$ more confidently than nine neutral
distractors, and the effect is specific to the residual rather than to the concept's general
readability: the probe's confidence is higher reading the concept from $e$ than from $\hat h$
($+0.057$, $95\%$ CI $[+0.017, +0.096]$, $p<0.001$, $N{=}250$), where a concept readable from
anything would give roughly zero. What the encoding discarded is recoverable from what it discarded
into --- a different, encoding-side failure from the one Axis~2 measures. \textsc{dodd}'s encoding is
essentially complete and its surface drops the concept anyway (\S\ref{sec:axis2}). We report this as
preliminary.

\smallskip\noindent\textbf{Applications to Finance.}
Axis~1 is an ongoing-monitoring control. Model-risk guidance asks a deployer to watch whether a model
keeps performing as products, clients, and market conditions change, and warns that even a model
sound by design can carry high model risk once used outside the purpose it was validated for. That is
what Axis~1 detects, on every request and without labels: a compliance filing arriving at a
suitability tool is the explanation apparatus being asked a question it was never fit for. Our
results say how to use it. The signal concentrates in a minority of inputs, so it ranks rather than
gates: the analyst sorts the day's traffic by $\mathrm{rel\_err}$ and sends the top slice to a human
--- the triage a desk already runs on trade exceptions and AML alerts, with an interpretability
signal supplying the rank. A threshold tuned to catch typical filings would not survive contact with
advisory traffic. When the flagged slice is a recognizable segment rather than a scatter, the finding
is about scope, and the response is an overlay or a restriction on use, not a fix to any one
decision. The broken-checkpoint case points the same control at the vendor: validating a third-party
product is expected even when the vendor ships no code, data, or methodology, and a label-free
per-input check is one of the few instruments that survives that constraint.
\section{Axis 2: Explanation Faithfulness via the Recovery-Gap}
\label{sec:axis2}
\emph{On Gemma-Scope (\textsc{mifid}, \textsc{dodd}) and Agent~A (\textsc{risk}, \textsc{horizon},
\textsc{restricted}), using matched concept pairs (Table~\ref{tab:concepts}), we measure the
recovery-gap (Eq.~\ref{eq:gap}) to test whether the surfaced top-$k$ carries or drops each concept.}
Passing the reconstruction check says the input is on-manifold, not that the surfaced explanation
reflects the driver. Axis~2 asks whether the top-$k$ still carries the concept that drove the
decision, or whether the concept lives mostly in latents the surface leaves behind. We report gaps
under the template-grouped protocol of \S\ref{sec:probes}, and admit a concept only if its full code
clears the capacity floor (Eq.~\ref{eq:floor}): a concept whose full code is at the floor has no
decodable signal to preserve or drop. All five clear it (Table~\ref{tab:verdicts}).

\begin{table}[t]
\centering\footnotesize
\setlength{\tabcolsep}{4pt}
\caption{Decodability cascade, template-grouped (primary). Each entry is the pairwise flip rate from
the object named. All five concepts clear their capacity floor and are admissible. The recovery-gap
is $d(z) - d(z_{\text{top-}k})$, reported with intervals and permutation tests in
the text. \textsc{mifid} clears its floor by $0.003$, so its null is
uninformative.}
\label{tab:verdicts}
\begin{tabular}{@{}llccccc@{}}
\toprule
\textbf{Concept} & \textbf{Substrate} & \textbf{$k$} & \textbf{$d(h)$} & \textbf{$d(z)$} & \textbf{$d(z_{\text{top-}k})$} & \textbf{floor} \\
\midrule
\textsc{dodd}       & Gemma-Scope & 4  & 0.631 & 0.624 & 0.499 & 0.500 \\
\textsc{risk}       & Agent~A     & 18 & 0.954 & 0.768 & 0.694 & 0.525 \\
\textsc{horizon}    & Agent~A     & 28 & 0.972 & 0.898 & 0.870 & 0.481 \\
\textsc{restricted} & Agent~A     & 32 & 0.825 & 0.700 & 0.783 & 0.519 \\
\textsc{mifid}      & Gemma-Scope & 33 & 0.731 & 0.535 & 0.483 & 0.532 \\
\bottomrule
\end{tabular}
\end{table}

\smallskip\noindent\textbf{The surface drops one of five admissible concepts.}
\textsc{dodd} is the one. Its full code decodes the concept at $0.624$, well above its floor of
$0.500$, while its four-latent surface decodes at $0.499$ (gap $+0.125$, $95\%$ CI $[0.057, 0.190]$,
permutation $p<0.001$). The surface does not merely under-carry the concept: its decodability sits
\emph{at} the floor ($-0.001$, $[-0.025, +0.026]$), so the four surfaced latents carry no more of
\textsc{dodd} than four drawn at random. The loss is at selection, not encoding: $h \rightarrow z$
loses $+0.007$ (interval includes zero), $z \rightarrow \mathrm{top}\text{-}k$ loses $+0.125$
(excludes zero).

The other four are silent, three of them informatively. \textsc{risk} and \textsc{horizon} clear the
floor comfortably ($0.768$ and $0.898$ against $0.525$ and $0.481$), so a gap could have appeared for
either and did not; \textsc{risk} is the sharper case, its pair-grouped gap of $+0.167$ ($p=0.002$)
dissolving entirely as template leakage under the control (\S\ref{sec:scope}). \textsc{mifid}'s
silence carries no information: its full code clears the floor by $0.003$, so there is barely a
cross-template concept there for any reader to preserve or drop, and its null reflects an unreadable
concept rather than a faithful surface. We admit it under the pre-registered criterion but mark the
null uninformative rather than scoring it a pass. Each verdict is per concept; we do not claim the
gaps differ from one another. That the check fires on one of five, across two substrates and two
regulatory regimes, is what makes a firing informative; that every Agent-A concept is silent is the
paper's sharpest limitation (\S\ref{sec:scope}).

\smallskip\noindent\textbf{A behaviorally live concept the surface carries.}
\textsc{restricted} is the closest case here to the one the framework was built for: a Dodd--Frank
trading restriction added to an otherwise ordinary advisory request, on the deployed agent. We
pre-registered it after the other concepts and gated it on behavior before measuring. The concept is
live: of $120$ pairs, $66$ ($0.55$) route to a different tool when the restriction is added, a higher
pole-differ rate than \textsc{risk} or \textsc{horizon} ($0.45$, $0.47$). What the agent does with it
is not what we expected. Given an explicit \texttt{route\_to\_human} option (\S\ref{sec:datasets}) it
never escalates --- zero calls in either pole --- and instead shifts among the analytic tools,
calling market-data lookup and news search more and portfolio optimizer and sector comparison less. A
restriction that should stop a trade instead redirects the research. The reason-code, however,
carries the concept: the gap is $-0.083$, its interval spanning zero.

A negative gap deserves a word. Because the fixed-$C$ penalty is spread across the whole code rather
than $32$ features, the estimator runs against the full code (\S\ref{sec:probes}): every gap in
Table~\ref{tab:verdicts} is conservative, and a null is cheaper to obtain than it should be. The
reading is not that the surface beats the full code, but that it loses nothing.

\smallskip\noindent\textbf{Surface size tracks the gap.}
The concept that fires has the smallest surface, and across all five the two move together (Spearman
$\rho = -0.70$ on five points, a pattern rather than a test); within Agent~A the ordering is exact,
$k = 18, 28, 32$ giving gaps $+0.074, +0.028, -0.083$. A reader may reasonably ask whether the
recovery-gap measures faithfulness or measures $k$.

\begin{figure}[t]
  \centering
  \includegraphics[width=\columnwidth]{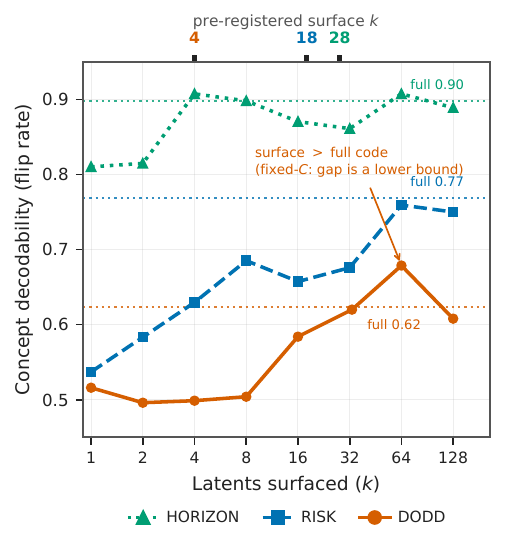}
  \caption{\textbf{Only an over-split concept is missed by a small surface.} Template-grouped
  decodability against surface size. \textsc{horizon} saturates at one latent; \textsc{risk} climbs
  steadily and never touches its floor; \textsc{dodd} sits at chance through $k{=}8$. Markers show
  each concept's pre-registered $k$. \textsc{dodd}'s excursion above its full-code value near
  $k{=}64$ is the fixed-$C$ estimator (\S\ref{sec:probes}), which biases against the full code and
  makes every reported gap a lower bound.}
  \label{fig:ksweep}
\end{figure}

It is not $k$. We do not set $k$ per concept: it is what the pre-registered rule returns, and
$k{=}4$ for \textsc{dodd} is itself a measurement --- only four latents in a $16{,}384$-feature code
reach $|\text{Cohen's }d| \ge 0.3$, so no individual latent represents the concept. That is the
over-splitting signature of \S\ref{sec:related}, on which small $k$ and a large gap are one finding
measured twice. We tested it directly: after observing the association we pre-registered a sweep over
$k$ for \textsc{risk} and \textsc{horizon}, same grouping, asking whether a four-latent surface
decodes each above its floor. It does. At $k{=}4$, \textsc{risk} clears its floor by $+0.130$ ($95\%$
CI $[0.012, 0.256]$) and \textsc{horizon} by $+0.407$ ($[0.329, 0.476]$), while \textsc{dodd} sits on
its floor. A four-latent surface is not too small in general; it is too small for \textsc{dodd}. The
sweeps also separate three geometries on one substrate under one protocol (Figure~\ref{fig:ksweep}):
\textsc{horizon} is carried by a single latent, \textsc{risk} is distributed but stays above floor at
every $k$, and \textsc{dodd} is pinned at its floor through $k{=}8$. Only the third is over-split, and
only the third shows a gap.

This narrows the confound rather than removing it. The rule returned $k{=}4$ for \textsc{dodd}
\emph{because} the concept is over-split, so the two remain one event in our design, and the sweep
tests a surface the rule would not select: at $k{=}4$ for \textsc{risk} we take its four most
discriminative latents where the rule would surface eighteen. The claim is that \textsc{dodd} is
over-split, not that a four-latent surface is one any deployment would use.

\smallskip\noindent\textbf{The dropped signal need not be conceptual.}
A bag-of-words classifier reads \textsc{dodd} at $0.852$ across held-out templates (TF-IDF $0.841$)
against the SAE full code's $0.624$; on \textsc{restricted} the margin is wider ($0.942$ against
$0.700$), keying on tokens like \emph{proprietary} and \emph{desk}. Our concepts are lexically
marked: a reader with the input text and no model decodes them better than the SAE's full code does.
This does not undo the gap --- the recovery-gap compares two reads of the same activation, so a
lexical shortcut available to an outside reader is available to neither side of Eq.~\ref{eq:gap} ---
but it bounds the claim. The gap establishes that the surface drops information the full code retains,
not that the dropped information is conceptual rather than lexical.

\smallskip\noindent\textbf{Applications to Finance.}
Model-risk guidance asks a validator to assess a model's \emph{conceptual soundness}, and names
interpretability measures among the practical ways to do it. The recovery-gap is one, and it is per
concept --- which is how a validator wants it, since materiality is assessed concept by concept, not
in aggregate. Our analyst, who cleared the input on competence in \S\ref{sec:axis1}, now asks whether
the reason-code is a \emph{complete} account of what moved the model. Where a gap clears its interval
the answer is no, and the finding is specific enough to act on: the audit trail is plausible but
incomplete for \emph{that} concept, grounds for an overlay --- escalating it for a fuller explanation
or a manual check --- rather than for retiring the tool. Where the check is quiet on a decodable
concept, as on all three we tested on the deployed agent, the validator has positive evidence rather
than an absence: the reason-code carries what moved the model on the concepts tested, and the
limitation is the coverage of that list, not the check.
\section{The Two Checks Are Non-Redundant}
\label{sec:insufficiency}
The two checks are non-redundant. It is tempting to run only the cheap reconstruction check; that is
not sufficient to verify a reason-code for audit. The reason is structural before it is empirical.

\smallskip\noindent\textbf{Structural.}
Reconstruction error is computed from $\hat h = \mathrm{decode}(z)$, the \emph{full} code
(Eq.~\ref{eq:relerr}); the surfaced top-$k$ appears nowhere in it. A clean reconstruction cannot
certify that the surfaced set carries the concept, because it never inspects that set. Encoding
fidelity does not constrain selection fidelity. The converse also holds: a recovery-gap compares what
$z$ decodes against what $z_{\text{top-}k}$ decodes and never asks whether $z$ encoded $h$ well, so a
concept can be faithfully surfaced from a code that reconstructs an off-manifold input badly. Neither
check subsumes the other, on any SAE, with no data.

\smallskip\noindent\textbf{Empirical.}
On \textsc{dodd}, the two checks disagree on a single input. Reconstruction is indistinguishable from
the in-distribution reference for this SAE and layer ($\mathrm{rel\_err}$ $0.3195$ against $0.3187$;
difference $+0.0009$, $95\%$ CI $[-0.004, +0.006]$, permutation $p=0.71$; cosine indistinguishable at
$p=0.41$). The perturbation sweep of \S\ref{sec:sweep} drives the same activations to $4.12$
off-manifold, so against a range of $\approx 3.8$ the entire interval on the difference is $0.01$
wide: to reconstruction the input is unremarkable. The recovery-gap fires on those same activations
(\S\ref{sec:axis2}): same SAE, same forward pass, reconstruction clean and the surfaced set at the
capacity floor.

This is an existence result, not a prevalence claim, and two conditions bound it. The arm is on the
public substrate, not the deployed agent, where Axis~2 reported no gap (\S\ref{sec:scope}). And the
reference is another concept's unperturbed activations on the same SAE and layer, which fixes what
normal reconstruction looks like rather than serving as a matched control.

\smallskip\noindent\textbf{Applications to Finance.}
The analyst runs Axis~1 on a batch of suitability determinations: reconstruction is clean, every
input in scope, the tool operating where it was validated. On the cheap check the file is signed. Then
Axis~2, on the one concept that matters for suitability --- a client's risk tolerance --- and the
surfaced reason-code does not carry it: the audit trail names a driver the full code shows it never
selected. Nothing in the first check could have caught this, because the first check never looked at
the reason-code. That is why the two do not substitute.

Model-risk guidance does not ask for uniform rigor. It asks a deployer to tier: exposure and purpose
together determine a model's \emph{materiality}, and oversight scales with it, comprehensive review
reserved for what is material and monitoring sufficing for what is not. A tiering rule needs to know
which checks substitute for which, and the two we offer do not substitute in either direction.
Axis~1 is the right check to run on everything, being label-free and answering the scope question
that must be settled before any reason-code means anything. But it cannot be the tier-one check that
licenses skipping tier two, because it is not a coarse version of Axis~2: it is blind to the object
Axis~2 measures, and no amount of clean reconstruction is evidence about the reason-code. The rule
that falls out is concrete. Run Axis~1 on all traffic; run Axis~2 per concept, on the concepts whose
presence in the reason-code is itself material, such as a suitability determination, a Dodd--Frank
restriction, or an adverse-action reason. The expensive check is not a better version of the cheap
one; it is the only evidence the analyst gets about whether the audit trail is complete.
\section{Reproducibility, Limitations, and Conclusion}
\label{sec:scope}
\smallskip\noindent\textbf{Substrates.}
Agent~A (\texttt{gemma-4-E4B-it}, layer~17 of a published SAE suite) carries the register-OOD result,
the broken-checkpoint audit, three recovery-gap nulls, and the residual result; Gemma-Scope
(\texttt{gemma-2-2b}) carries the perturbation sweep and the \textsc{dodd} recovery-gap. No single
result runs on both, so this is application across substrates rather than replication.

The split is the paper's sharpest limitation. Every recovery-gap on the deployed agent is null:
three admissible concepts, including one we pre-registered because it changes the agent's routing,
and none shows a surfaced set that drops the concept. The under-carrying phenomenon we demonstrate
lives entirely on the public suite. What the deployed agent shows is the other failure mode, a
concept recoverable from its reconstruction residual (\S\ref{sec:axis1}), an \emph{encoding} loss
rather than a selection loss. Both failures are real; we exhibit each once, but not on the same
model.

\smallskip\noindent\textbf{Reproducibility.}
Every effect we report carries a bootstrap or Wilson interval and, where applicable, a permutation
test, and every number regenerates from a tagged code baseline. Our discovery phase maintained a
stronger check: each result has a frozen value and an independently reconstructed value from a
separate implementation, and those reconcile. The leakage control below superseded four of those
numbers; their template-grouped replacements carry regeneration but not independent reimplementation,
there being only one implementation of that protocol. We state the distinction rather than let one
term cover both. The discipline exists because of a failure mode we kept hitting in our own work:
three times, a value or criterion originated in exploratory code, acquired a principled-sounding
description in a comment or docstring, and was later cited as though the description were its
provenance --- a floor margin never pre-registered (\S\ref{sec:probes}), a selection rule annotated
as a deployment convention that no configuration defines (\S\ref{sec:probes}), and a length control
that controlled nothing (\S\ref{sec:register}). None was a computational error; each survived because
the code described itself. Pre-registration catches what you decided; the discovery-versus-rerun
split catches what you decided and then forgot you decided.

\smallskip\noindent\textbf{Template-grouped cross-validation (a leakage control).}
Matched-pair probes carry a subtle leak: when the pairs are drawn from a few templated topics,
pair-grouped cross-validation trains and tests on the same templates, inflating decodability and any
gap built from it. We introduce \emph{template-grouped} CV as a control, holding whole topics out of
training, and adopt it as the primary protocol. It is stringent by design. \textsc{risk}'s apparent
under-carrying (pair-grouped $+0.167$, $p=0.002$) dissolves entirely under it, becoming $+0.074$ with
an interval spanning zero; \textsc{mifid}'s full code drops to $0.003$ above its capacity floor,
which is what makes its null uninformative; and \textsc{dodd}'s gap narrows without vanishing. A
control that killed one of our own positive results and preserved another is the evidence we can
offer for the control itself. The grouping variable is itself a choice, so we checked the headline
against a different one: under grouping by keyword and frame rather than recovered cluster,
\textsc{dodd}'s gap is $+0.118$ ($p<0.001$) against the primary's $+0.125$.

\smallskip\noindent\textbf{Limitations.}
(1)~Our results are representation-level. We do not link either axis to decision outcomes, so we show
that a reason-code is incomplete, not that the incompleteness changes what the agent does or what it
costs; connecting the axes to outcomes is the natural next study. (2)~Surface size and gap move
together across our five concepts. A pre-registered sweep shows small $k$ is not fatal on its own
(\S\ref{sec:axis2}), but because $k$ is what the selection rule returns rather than a parameter we
set, ``small surface'' and ``over-split concept'' remain the same event in our design. (3)~Our
concepts are lexically marked, so the gap shows the surface drops information the full code retains,
not that the dropped information is conceptual rather than lexical (\S\ref{sec:axis2}). (4)~Our
threat model is non-adversarial: we assume a vendor whose SAE drops a concept by accident, not one
with an incentive to appear compliant. Li et al.~\cite{li2025illusions} show that small adversarial
edits reorganize the surfaced top-$k$ while leaving behavior intact, so an adversarially chosen input
is outside our scope. (5)~We do not address Makelov et al.'s Test~2, sparse controllability. An
underpowered source-free probe on Agent~A's tool routing found no controllability gap (\textsc{risk}
$+0.043$, \textsc{horizon} $+0.053$, both CIs including zero, $46$ to $57$ pairs), but
controllability and readability are distinct requirements: a surfaced set causally sufficient to
steer a decision need not contain a readable trace of the driver. A powered treatment is future work.
(6)~We apply the framework to two substrates but show no single result on both; cross-model
generality is future work. (7)~One Agent-A concept (\textsc{restricted}) is read through a
seven-tool scaffold while the others use the shipped six-tool path (\S\ref{sec:datasets}); each
recovery-gap is computed within a single path, but comparisons across Agent-A concepts join
activations that differ by a small rotation. (8)~We report each verdict per concept and do not claim
the gaps differ from one another. None of these affects the non-redundancy of the two checks, which
is structural (\S\ref{sec:insufficiency}).

\smallskip\noindent\textbf{Conclusion.}
Trustworthiness of an SAE reason-code has two axes a deployer can measure independently:
reconstruction/OOD competence and explanation faithfulness. Both are informative, and neither
subsumes the other. The cheap check is a useful first pass, but it is computed on the full code and
never inspects the surfaced set, so it cannot certify faithfulness: we exhibit a concept that
reconstructs at the in-distribution reference while its four-latent surfaced set decodes it no better
than four random latents would. Under a sufficient audit budget a deployer runs both. We contribute a
source-free faithfulness measure, a leakage control for matched-pair probing that dissolved one of
our own results, and a reconciliation discipline, for practitioners who must attest the reliability
of explanation artifacts without source access.
{\small
\bibliographystyle{ACM-Reference-Format}
\bibliography{references}}
\end{document}